\documentclass[10pt]{article}
\usepackage[a4paper,margin=1in]{geometry}
\usepackage[T1]{fontenc}
\usepackage{lmodern,microtype}
\usepackage{amsmath,amssymb}
\usepackage{booktabs,graphicx,xcolor,enumitem,caption}
\usepackage[round,sort]{natbib}
\usepackage{tikz}
\usetikzlibrary{positioning,arrows.meta}
\usepackage[colorlinks=true,allcolors=black,urlcolor=blue!50!black]{hyperref}
\hypersetup{pdftitle={Feedback Bench: Ranking Products by What Their Users Say in Public},pdfauthor={Vivek Kaushal}}
\makeatletter\g@addto@macro\UrlBreaks{\do\-}\makeatother
\setlist{itemsep=1pt,topsep=3pt}
\makeatletter\renewcommand\paragraph{\@startsection{paragraph}{4}{\z@}{1.8ex \@plus .5ex \@minus .3ex}{-1em}{\normalfont\normalsize\bfseries}}\makeatother
\newcommand{\WindowStart}{2026-08-31}
\newcommand{\WindowEnd}{2026-12-20}
\newcommand{\BuiltOn}{2026-12-21}
\newcommand{\WindowWeeks}{16}
\newcommand{\CollectedMillions}{1.81}
\newcommand{\CodingAgents}{15}

\newcommand{\CodingCollected}{1{,}060{,}384}

\newcommand{\CodingOwnVenueShare}{69}

\newcommand{\CodingRefused}{16}
\newcommand{\CodingRejectShare}{31}
\newcommand{\CodingFirstHandShare}{74}

\newcommand{\CodingNotFirstHandShare}{26}
\newcommand{\CodingComplaintShare}{68}
\newcommand{\CodingAuthorsReviewed}{437}
\newcommand{\CodingAuthorsDropped}{53}
\newcommand{\CodingLeader}{OpenCode}
\newcommand{\CodingLeaderScore}{70.8}
\newcommand{\CodingLoveMin}{0.415}
\newcommand{\CodingLoveMax}{0.611}
\newcommand{\CodingShareMin}{0.02}
\newcommand{\CodingShareMax}{29.0}
\newcommand{\CodingComponentCorr}{$-$0.11}
\newcommand{\PersonalAgents}{13}

\newcommand{\PersonalCollected}{748{,}424}

\newcommand{\PersonalOwnVenueShare}{21}

\newcommand{\PersonalRefused}{4}
\newcommand{\PersonalRejectShare}{37}
\newcommand{\PersonalFirstHandShare}{68}

\newcommand{\PersonalNotFirstHandShare}{32}
\newcommand{\PersonalComplaintShare}{43}
\newcommand{\PersonalAuthorsReviewed}{188}
\newcommand{\PersonalAuthorsDropped}{55}
\newcommand{\PersonalLeader}{Muse}
\newcommand{\PersonalLeaderScore}{76.3}
\newcommand{\PersonalLoveMin}{0.429}
\newcommand{\PersonalLoveMax}{0.612}
\newcommand{\PersonalShareMin}{0.14}
\newcommand{\PersonalShareMax}{30.3}
\newcommand{\PersonalComponentCorr}{+0.03}
\newcommand{\CodingTopTwoShare}{54}
\newcommand{\CodingFewestJudging}{43}
\newcommand{\CodingAccountNorm}{7.1}
\newcommand{\PersonalActNorm}{79.4}
\newcommand{\PersonalVendorNorm}{27.2}

\newcommand{\LabOne}{labeller~L1}
\newcommand{\LabTwo}{labeller~L2}
\newcommand{\XLab}{labeller~X}
\newcommand{\OwnAgent}{Product~P}
\newcommand{\OtherAgent}{Product~Q}
\newcommand{\ModelNote}{This paper does not name the language models that apply the method. The production labeller was replaced once, the labels differ between models, and we have not recomputed the ranking under another vendor's labels. We refer to the production labeller as L1 (weeks before 12 October 2026) and L2 (its successor from the same vendor, from that week), and to a model from a second vendor as labeller~X. Each vendor also makes one of the ranked coding agents; in the bias test of Section~\ref{sec:crossvendor} we call the product of the L1 vendor Product~P and the product of the X vendor Product~Q.}

\newcommand{\logit}{\operatorname{logit}}
\newcommand{\sigm}{\operatorname{\sigma}}

\title{Feedback Bench: Ranking Products by What Their Users Say in Public}
\author{Vivek Kaushal\\Enterpret\\\small\url{https://feedbackbench.com}}
\date{Build of \BuiltOn{} \quad(Feedback Bench 1.1)}

\begin{document}
\maketitle

\begin{abstract}
Controlled tests and short expert reviews record little of what it is like to pay for a product and depend on it for months, and solicited ratings reach only the users who are asked. Users write about that in public, week after week. We present Feedback Bench, a method that ranks the products of a category from organic public feedback, and its first application: AI products, where controlled benchmarks dominate evaluation. The build reported here covers \WindowWeeks{} weeks and holds \CollectedMillions{} million post--product pairs about \CodingAgents{} coding agents and \PersonalAgents{} personal agents from Reddit, X, YouTube, app stores and review sites. A large language model labels each post against a codebook of product mechanisms induced from the category's own posts; a second pass lets only stances from the author's own use count as ratings. The unit of analysis is the user-week. Each product gets two measures: \emph{popularity}, the log share of recency-weighted distinct accounts that discuss it, and \emph{customer love}, a shrunk log-odds lift of its users' ratings over a leave-one-out peer norm, standardised across areas. The Feedback Score is the equal-weight mean of the two standardised measures, restated with mean 50 and standard deviation 10. A clustered bootstrap gives intervals and rank ranges. We report a one-at-a-time sensitivity analysis, inter-model agreement and a cross-vendor test of labeller bias, run on the first labeller's early coding-agent labels. The broad order is stable under every sensitivity variant except an earlier geometric-mean formula and the single components (Kendall's $\tau_b$ of at least 0.82, though one product can move four places); no variant changes the labeller or switches off the first-hand filter or the account review. In each category the first product stays first when its users are resampled, but not under every choice of area and recency weights.
\end{abstract}

\section{Introduction}

A controlled test measures a product on fixed tasks, and an expert review records a reviewer's limited time with it. Review sites collect ratings, some of which the vendors solicit. Users describe their own experience of a product in forums, on social platforms and in app stores, mostly unprompted and at scale.

The standard way to compare AI products is a task suite: resolve a GitHub issue \citep{jimenez2024swebench}, complete a web task \citep{zhou2023webarena}, operate a desktop \citep{xie2024osworld}, or answer an assistant-style question \citep{mialon2023gaia}. These suites measure capability under control. They have known problems of contamination, cost and scaffold dependence \citep{kapoor2024agents,kapoor2025hal,deng2025swebenchpro}, and they are limited in scope. Users of a deployed AI system pay for a plan and meet its usage quota. None of this appears in a sandbox, and practitioners who build products on language models report that general benchmarks tell them little about their own use case, so teams write their own tests \citep{vandermaden2026gap}.

This paper describes Feedback Bench, a method that turns public feedback into a ranking of the products in a category, and reports the checks we ran on the ranking. The method needs a category of competing products, public channels where their users write, and a codebook induced from those users' own posts. We develop and test it on AI products because they change weekly, are discussed densely in public, and are otherwise evaluated mostly in the lab. For the \WindowWeeks{} weeks from \WindowStart{} to \WindowEnd{}, the build holds \CodingCollected{} post--product pairs about coding agents and \PersonalCollected{} about personal agents. We write \emph{product} for the thing ranked; in both categories studied here every product is an AI agent.

Organic feedback violates several assumptions that a simple average needs. Posts depend on each other: one frustrated user can write twenty comments in one thread. Volume differs by two to three orders of magnitude between products in one category. A small community of enthusiasts can post a high share of praise. A large share of stances, praise and complaint alike, are reactions to an announcement or a price change, hopes to try a product, or relayed reports: \CodingNotFirstHandShare\% of the coding and \PersonalNotFirstHandShare\% of the personal judging pairs we read are not first-hand (Section~\ref{sec:firsthand}).

Feedback Bench is built by Enterpret, a company that sells feedback analytics. Section~\ref{sec:ethics} states the conflict of interest. \ModelNote

\section{Related work}

\paragraph{Task benchmarks for AI systems.} SWE-bench \citep{jimenez2024swebench}, WebArena \citep{zhou2023webarena}, OSWorld \citep{xie2024osworld}, GAIA \citep{mialon2023gaia} and $\tau$-bench \citep{yao2024taubench} score agents on fixed tasks. The Holistic Agent Leaderboard standardises harnesses and reports cost \citep{kapoor2025hal}.

\paragraph{Human preference and in-product evaluation.} Chatbot Arena ranks models from blind pairwise votes \citep{chiang2024arena}; Copilot Arena and Inclusion Arena move the vote inside real tools and apps \citep{chi2025copilotarena,wang2025inclusion}; HUMAINE collects multi-dimensional pairwise judgments from a recruited, stratified panel \citep{petrova2026humaine}. All elicit a judgment inside an instrument the evaluator controls, and such instruments can be gamed by selective submission by providers \citep{singh2025illusion} or by rigging votes \citep{min2025rigging}. Our signal is unelicited: it comes from public channels where nobody asks users for a judgment. Some of these channels, such as a product's own subreddit and the replies to its official handle, are venues its vendor runs or can influence. This removes elicitation effects, adds self-selection, and leaves the signal open to manipulation.

\paragraph{Usage in the wild.} WildChat and WildBench use real user prompts \citep{zhao2024wildchat,lin2024wildbench}; Clio, and a study of the economic tasks in millions of conversations with one assistant, classify real conversations of a single vendor \citep{tamkin2024clio,handa2025economic}. None of these records whether users were satisfied, and each draws on conversations with a single vendor's models.

\paragraph{Mining reviews.} Aspect-based opinion mining extracts structured feedback from review text \citep{hu2004mining,pang2008opinion}. Work on online reviews documents self-selection \citep{hu2017selfselection} and manipulation \citep{luca2016fake}. G2, a commercial software-review site, scores each product on two components, Satisfaction and Market Presence, and ranks the products of a category by a combined G2 Score \citep{g2scoring}; our two-component score has the same two-part structure, with popularity in place of market presence. Studies of developers' public discussion of AI coding tools exist; the one we found examines security concerns about a single assistant on Stack Overflow, Reddit and Hacker News \citep{diazferreyra2026copilot}.

\paragraph{Language models as annotators.} Language models can match or exceed crowd workers on some text-annotation tasks \citep{gilardi2023chatgpt}, but their accuracy varies widely by task and they often fall short of replacing human labels \citep{ziems2024css,pangakis2023validation}. Model judges can favour their own outputs \citep{panickssery2024self}, although a first test on one benchmark could not settle the question \citep{zheng2023judging}; whether a labeller favours \emph{its vendor's product} in third-party text is a different question, which we test in Section~\ref{sec:crossvendor}.

\paragraph{Composite indicators and league tables.} We follow the composite-indicator literature on normalisation, weighting and sensitivity analysis \citep{oecd2008handbook} and the league-table literature on reporting rank uncertainty \citep{goldstein1996league}.

\section{Data}\label{sec:data}

\subsection{Categories and products}

A \emph{category} is a set of products that compete for the same job and are compared only with each other, on criteria written for that category. This paper covers two: coding agents (\CodingAgents{} ranked) and personal agents (\PersonalAgents{} ranked), which act for a person in their own life. A new personal agent also needs at least 100 counted first-hand judging posts. The coding roster was formed before this rule, with no minimum, and one of its \CodingAgents{} agents has fewer (\CodingFewestJudging{} in this build). For personal agents the definition test is the share of a product's rated user-weeks that concern life tasks rather than work output. The coding roster is our selection: we audited candidate agents for subreddits, official handles and review pages and chose which to add. App builders, retired products and products with only parent-brand channels are not measured. Every product on the roster is ranked once its launch embargo has passed.

\subsection{Collection}

Posts are collected through the source integrations of the Enterpret platform. Each product is collected through the routes set up for it, which are of four kinds:
\begin{enumerate}
\item posts and comments in the product's official subreddits, where it has one;
\item Reddit posts and comments whose own text names the product, from every subreddit we collect and, where a keyword search of Reddit was set up for the product, from that search (all coding agents; six of the thirteen personal agents);
\item X posts that mention the product's official handle and, for most personal agents, an X search of the product's names (the search alone where no handle exists);
\item for coding agents, G2 and Trustpilot reviews where the product has a page; for personal agents, YouTube comments under videos that name the product (eight of the thirteen), and App Store and Play Store reviews of the product's own app (seven of the thirteen).
\end{enumerate}
Reviews of a parent brand are excluded. Not every product has every route; Appendix~\ref{app:params} lists the gaps. On Reddit, AutoModerator, deleted accounts, accounts with no name and names ending in ``bot'' are dropped at export. The window starts on \WindowStart{} and grows by one Monday-to-Sunday week each week; this paper uses the build of \BuiltOn{}, which holds \WindowWeeks{} weeks.

\subsection{Attribution}

Product names are often ordinary words: ``cursor'' is a mouse cursor, ``amp'' an amplifier, ``muse'' and ``spark'' common words. A post in a product's own venue (its subreddit, or its own app-store page) counts for that product. Any other post counts only when the labeller marks it as about the product. A post that discusses two products counts for both, so the unit of collection is the post--product pair. Table~\ref{tab:funnel} gives the counts. Outside own venues the labeller rejects \CodingRejectShare\% of coding pairs and \PersonalRejectShare\% of personal pairs.

\begin{table}[t]
\centering\small
\begin{tabular}{lrrrrr}
\toprule
\multicolumn{6}{l}{\emph{Coding agents}} \\ \midrule
Stage & Reddit & X & G2 & Trustpilot & Total \\ \midrule
Post--product pairs in the build & 689{,}446 & 370{,}197 & 606 & 135 & 1{,}060{,}384 \\
\quad in the product's own venue & 636{,}301 & -- & -- & -- & 636{,}301 \\
\quad elsewhere & 53{,}132 & 370{,}194 & 606 & 135 & 424{,}067 \\
\quad\quad confirmed as about the product & 42{,}473 & 247{,}460 & 603 & 131 & 290{,}667 \\
Counted pairs & 678{,}774 & 247{,}460 & 603 & 131 & 926{,}968 \\
First-hand judging pairs & \multicolumn{4}{c}{} & 257{,}397 \\
Users (product, platform) & \multicolumn{4}{c}{} & 278{,}843 \\
User-weeks & \multicolumn{4}{c}{} & 460{,}789 \\
Rated area user-weeks & \multicolumn{4}{c}{} & 198{,}652 \\
\bottomrule
\end{tabular}

\vspace{6pt}
\begin{tabular}{lrrrrrr}
\toprule
\multicolumn{7}{l}{\emph{Personal agents}} \\ \midrule
Stage & Reddit & X & YouTube & App Store & Play Store & Total \\ \midrule
Post--product pairs in the build & 60{,}612 & 507{,}927 & 124{,}320 & 21{,}463 & 34{,}102 & 748{,}424 \\
\quad in the product's own venue & 49{,}884 & -- & -- & 21{,}463 & 34{,}102 & 105{,}449 \\
\quad elsewhere & 10{,}727 & 507{,}924 & 124{,}320 & -- & -- & 642{,}971 \\
\quad\quad confirmed as about the product & 9{,}236 & 348{,}178 & 50{,}200 & -- & -- & 407{,}614 \\
Counted pairs & 59{,}120 & 348{,}178 & 50{,}200 & 21{,}463 & 34{,}102 & 513{,}063 \\
First-hand judging pairs & \multicolumn{5}{c}{} & 163{,}530 \\
Users (product, platform) & \multicolumn{5}{c}{} & 286{,}371 \\
User-weeks & \multicolumn{5}{c}{} & 367{,}643 \\
Rated area user-weeks & \multicolumn{5}{c}{} & 131{,}623 \\
\bottomrule
\end{tabular}
\caption{From the pairs in the build to rated user-weeks. The labeller declined \CodingRefused{} coding and \PersonalRefused{} personal pairs, which are excluded and appear only in the first row. Counted pairs, first-hand judging pairs and user-weeks are counted before account review; users and rated area user-weeks are counted after it. A user-week can be rated in several areas.}\label{tab:funnel}
\end{table}

\section{Measurement}\label{sec:measure}

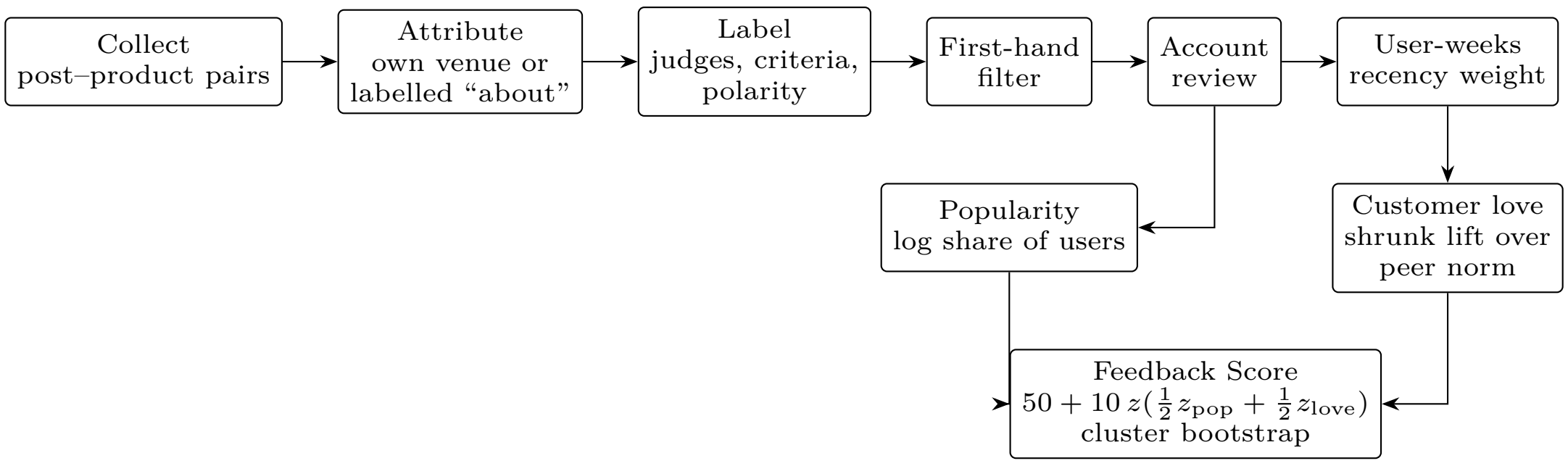
\begin{figure}[t]
\centering
\begin{tikzpicture}[node distance=5mm, every node/.style={font=\scriptsize}, box/.style={draw, rounded corners=1.5pt, align=center, inner sep=3pt, minimum height=8mm}, >={Stealth[length=1.6mm]}]
\node[box] (a) {Collect\\post--product pairs};
\node[box, right=of a] (b) {Attribute\\own venue or\\labelled ``about''};
\node[box, right=of b] (c) {Label\\judges, criteria,\\polarity};
\node[box, right=of c] (d) {First-hand\\filter};
\node[box, right=of d] (e) {Account\\review};
\node[box, right=of e] (f) {User-weeks\\recency weight};
\node[box, below=7mm of d] (g) {Popularity\\log share of users};
\node[box, below=7mm of f] (h) {Customer love\\shrunk lift over\\peer norm};
\node[box, below=7mm of g, xshift=17mm] (i) {Feedback Score\\$50+10\,z(\tfrac12 z_{\mathrm{pop}}+\tfrac12 z_{\mathrm{love}})$\\cluster bootstrap};
\draw[->] (a)--(b); \draw[->] (b)--(c); \draw[->] (c)--(d); \draw[->] (d)--(e); \draw[->] (e)--(f);
\draw[->] (e) |- (g); \draw[->] (f)--(h); \draw[->] (g) |- (i); \draw[->] (h) |- (i);
\end{tikzpicture}
\caption{The pipeline. Popularity uses every counted pair of an account that passes review; customer love uses only first-hand stances from those accounts.}\label{fig:pipeline}
\end{figure}

Figure~\ref{fig:pipeline} shows the steps from collected posts to the Feedback Score.

\subsection{The codebook}

A \emph{criterion} names one product mechanism that one team could own and one post can show, such as the usage quota or the sign-in flow. Six rules define a valid criterion: it names a mechanism, never an adjective; it has one owner; it is visible in one post; it has an explicit boundary with its nearest neighbours; it is the same for every product; and praise and complaint share it, with polarity recorded per mention. Criteria sit in nine \emph{areas} per category, ordered along the user's path from paying to dealing with the vendor (Table~\ref{tab:areas}).

Each codebook was built from the category's own posts, adapting the iterative, team-based codebook development of \citet{macqueen1998codebook} (definitions in the speakers' own terms, independent coders, revision until definitions separate) to language models as coders. (1) We drew a sample stratified by product: 1,423 judging posts across eleven coding agents; 5,666 posts across five personal agents, of which 2,367 judge a product. (2) A model listed the concrete things each post praises or complains about, in the post's terms, with a verbatim quote and with no categories supplied (3,610 items for personal agents). (3) A model grouped the items into candidate criteria under the six rules. (4) Two models independently assigned every item to one criterion; criteria they could not tell apart were merged or given sharper boundaries, over two to three rounds. Final agreement on the assigned criterion was 76.9\% for coding (64 options: the 63 criteria and a catch-all for verdicts that name no mechanism) and 82.3\% for personal agents (54 options), and 86.6\% and 87.9\% on the area. These are raw percentages, not chance-corrected, and were measured on the items used to merge and sharpen the criteria. Ten personal-agent criteria whose per-criterion agreement stayed under 0.55 are marked provisional in the codebook. Seventeen coding criteria are under 0.55 on the same measure; none is marked provisional. Provisional criteria are counted like the others. Agents added after the sample was drawn did not contribute to the codebook.

\begin{table}[t]
\centering\footnotesize\setlength{\tabcolsep}{4pt}
\begin{tabular}{lrrr@{\hskip 14pt}lrrr}
\toprule
\multicolumn{4}{c}{Coding agents} & \multicolumn{4}{c}{Personal agents}\\
Area & $k$ & $w$ & Norm & Area & $k$ & $w$ & Norm\\
\midrule
Paying and limits & 11 & 0.304 & 27.3 & Paying for the agent & 6 & 0.150 & 34.8 \\
Setting up and connecting & 5 & 0.050 & 39.6 & Getting access and set up & 4 & 0.063 & 35.8 \\
Choosing models & 4 & 0.100 & 24.6 & Connecting accounts, sites and devices & 5 & 0.060 & 49.2 \\
Instructing and context & 8 & 0.059 & 28.7 & Talking to the agent & 6 & 0.136 & 58.3 \\
Doing the work & 18 & 0.250 & 51.7 & Getting tasks done & 15 & 0.257 & 79.4 \\
Checking and finishing & 4 & 0.027 & 48.9 & Running on its own & 6 & 0.159 & 76.6 \\
Interface and sessions & 5 & 0.074 & 38.3 & Staying in control & 4 & 0.081 & 58.1 \\
Reliability and speed & 4 & 0.095 & 21.4 & Trusting it with data and safety & 4 & 0.030 & 29.0 \\
Account and support & 4 & 0.042 & 7.1 & Dealing with the vendor & 3 & 0.064 & 27.2 \\
\bottomrule
\end{tabular}
\caption{Areas, number of criteria $k$, area weight $w$ (the area's share of all recency-weighted rated user-weeks), and the pooled positive share in percent.}\label{tab:areas}
\end{table}

\subsection{Labelling}

One language model labels the post--product pairs with the codebook as the system prompt, up to twenty pairs per request, with schema-constrained output. For personal agents the instruction also lists the products, with what each is and what it is not, so that the model can tell a product from its namesakes. For each pair it records \emph{about} (does the post refer to this product), \emph{judges} (does it take a stance on the product; a question or a news link can be about a product without judging it), and, for judging posts, the \emph{criteria} the stance names with \emph{praise}, \emph{complaint} or \emph{mixed} for each, and an \emph{overall} polarity that names no criterion. One model labels each week, so every product in a week is labelled the same way; a late post is labelled by its week's model. Complaints are \CodingComplaintShare\% of the polar criterion labels on first-hand judging pairs for coding agents and \PersonalComplaintShare\% for personal agents, counted before account review.

\subsection{First-hand filter}\label{sec:firsthand}

Many X posts about these products are replies to a product's official handle, and many of those applaud an announcement: ``exciting release!''. Such a post says how an announcement was received and nothing about using the product, yet a label that asks only whether a post judges a product counts it as a rating. A second model pass therefore reads every judging pair and marks whether the stance comes from the author's own use: the author reports what the product did, what it cost, or how it fits their work. Appendix~\ref{app:prompt} gives the instruction, with what counts as first-hand and what does not. Only first-hand stances count as ratings anywhere in the method. Of the judging pairs of ranked products that the pass reads, \CodingFirstHandShare\% (coding) and \PersonalFirstHandShare\% (personal) are first-hand. The share differs by product, so without the filter a product's ratings would rise on the applause its announcements draw. The filter works on ratings only: popularity counts the accounts that discuss a product, applause included (Section~\ref{sec:score}), so announcements can still lift a product there. The pass records only whether a stance is first-hand, so we cannot say how many of the other stances are announcement reactions and how many are hopes, relayed reports or promotion.

\subsection{Account review}\label{sec:review}

Each account counts once per week, but an account can still be a vendor employee, a bot or a promoter. An account is flagged for a product when it has 40 or more first-hand ratings in the window, posts the same text three or more times, or writes two or more posts in a product team's voice (``we shipped'', ``our users''). A model reads a sample of each flagged account's posts and marks it as a user, vendor staff, automated, or promotion; only users count, and an account whose posts the model declines to review is left out as well. We also keep a short list, made by hand, of accounts that we have found to work on a product, and leave them out. Posts that match a pattern for sharing a referral, invitation, redeem or promo code are dropped, whoever wrote them. The review is narrow: in this build it read \CodingAuthorsReviewed{} coding and \PersonalAuthorsReviewed{} personal account--product pairs of ranked products and removed \CodingAuthorsDropped{} and \PersonalAuthorsDropped{}.

\subsection{New products}\label{sec:newproducts}

A launch week differs from a steady state: it draws early adopters, free trials, replies to the vendor's own launch posts, and sometimes paid campaigns. A product is ranked only once one full week after its launch is in the window; before that it is not shown and enters no score, norm or weight, so incumbents' scores do not move while it waits; they move when it is promoted, as any relative score does. Posts dated before the launch date never count (Appendix~\ref{app:params} gives the launch dates). A new product that trips one of four checks (an empty week, more than 50\% of first-hand user-weeks coming from the feed of the vendor's own handle, more than 15\% of judging posts from the top five authors, or more than 2\% with paid-campaign signals) is published only after a dated review note is recorded for the check it failed.

\subsection{The unit: the user-week}\label{sec:unit}

Posts by one person depend on each other, so the person is the sampling unit \citep{altman1997units}. The unit is the \emph{user-week}: one account, on one platform, about one product, in one week. A person's weeks remain related, so uncertainty is computed by resampling whole users. For each criterion $c$, the value of a user-week is the sum over the user's first-hand judging posts that week of $+1$ for praise, $-1$ for complaint and $0$ for mixed. A positive sum makes a positive user-week, a negative sum a negative one, and zero is not rated. A criterion's value also adds to its area. The overall stance of a user-week is the same sum over every label of its posts, the overall polarity included; Table~\ref{tab:standings} counts rated user-weeks by it. An account on Reddit and an account on X are different users, so a user here is an account; a review with no reviewer name is its own user.

We weight recent weeks more, which is our choice for a current ranking. Each user-week in week $t$ carries the weight
\begin{equation}
r(t) = 0.5^{(T-t)/h},\qquad h = 4 \text{ weeks},
\end{equation}
where $T$ is the latest full week. The sums of positive and negative user-weeks in the equations below are sums of these weights; counts reported in tables are unweighted.

\section{Scoring}\label{sec:score}

\subsection{Popularity}

Let $U_a$ be the number of users with at least one counted post for product $a$, each weighted by the recency of their latest week. Share of voice is $S_a = U_a / \sum_b U_b$. A complaint counts the same as praise. Popularity enters the score as $\log S_a$, so every tenfold increase in users is the same step; for display it is rescaled to $[0,1]$ between the least- and most-discussed products. Popularity counts the accounts behind a product's counted posts; installs and total users are not measured. It counts every counted pair of an account that passes review, whether or not the post judges the product, and it is not filtered for first-hand use. Posts in a product's own venue are \CodingOwnVenueShare\% of the counted coding pairs and \PersonalOwnVenueShare\% of the counted personal pairs (Table~\ref{tab:funnel}), so a product with no subreddit or no handle reaches this count through fewer routes (Appendix~\ref{app:params}).

\subsection{Customer love}

Customer love measures how well a product's users rate it \emph{relative to the users of the other products on the same criteria}. For product $a$ and area or criterion $c$, let $P_{ac}$ and $N_{ac}$ be the weighted positive and negative user-weeks.

\paragraph{Peer norm.} The norm for $a$ is the smoothed positive share of all \emph{other} products:
\begin{equation}
\pi_{ac} = \frac{\sum_{b\neq a} P_{bc} + 1}{\sum_{b\neq a} (P_{bc}+N_{bc}) + 2}.
\end{equation}
The norm uses only the other products' users. This matters most for the largest products: two coding agents supply \CodingTopTwoShare\% of the recency-weighted rated area user-weeks, and with a pooled norm they would be measured largely against themselves. The price is that each product has its own yardstick; Section~\ref{sec:sensitivity} shows the ranking under a norm that includes a product's own users.

There is one norm for all channels. A norm weighted by a product's own channel mix would rest on which other products are discussed on each channel as much as on the channel's tone, and could excuse a product for low ratings where it is mostly discussed. The single norm does not adjust for tone. Within the same product, Reddit and X ratings can differ: for personal agents Reddit's are on average the more negative, and for coding agents the direction varies by product. A product that draws more of its ratings from a harsher channel is rated lower for it.

\begin{figure}[t]
\centering
\begin{minipage}{0.47\linewidth}\centering
\includegraphics[width=\linewidth]{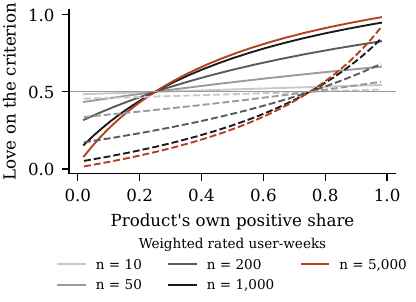}
\end{minipage}\hfill
\begin{minipage}{0.5\linewidth}
\caption{Shrinkage toward the peer norm with $m=200$. Solid lines: peer norm 25\%. Dashed lines: peer norm 75\%. With ten rated user-weeks, even a 90\% positive share barely moves love away from 0.5; with 5,000 the product's own share decides.}\label{fig:shrink}
\end{minipage}
\end{figure}

\paragraph{Shrinkage.} A share from a handful of users is unreliable. We shrink it toward the peer norm, as in empirical Bayes estimation \citep{efron1975stein}, by adding $m=200$ imaginary user-weeks that rate the product exactly at its peer norm, a beta prior of strength $m$ \citep{gelman2013bda}. The Stein estimator would estimate $m$ from the data; here it is fixed in advance:
\begin{equation}
p_{ac} = \frac{P_{ac} + m\,\pi_{ac}}{P_{ac}+N_{ac}+m}.
\end{equation}
With a norm of 40\%, a product with 5 positive and 2 negative weighted user-weeks moves from a raw 71\% to 41\%; one with 3,500 and 1,500 moves from 70\% to 69\%. At 200 weighted user-weeks the product's own evidence and the norm count equally (Figure~\ref{fig:shrink}). The counts are recency-weighted, so 200 weighted user-weeks correspond to more unweighted ones, and the shrinkage is applied in each area separately. Ranking by shrunk estimates is common, but in general it does not minimise expected loss on ranks; it gives the same order as most loss-optimal rank rules when the posterior distributions are stochastically ordered \citep{lin2006loss}; we have not tested another rule.

\paragraph{Lift.} The shrunk share is compared with the norm on the log-odds scale, where a move from 5\% to 10\% counts for more than one from 45\% to 50\%:
\begin{equation}
L_{ac} = \logit p_{ac} - \logit \pi_{ac}.
\end{equation}
We report $\sigm(L_{ac})$ as the product's love on $c$; 0.5 is exactly the peer norm. A love above 0.5 means a product is rated more positively than its peers; most of its ratings can still be negative.

\paragraph{Aggregation.} Customer love combines the nine area lifts with weights that are the same for every product:
\begin{equation}
G_a = \sigm\Big(\sum_{\text{areas } c} w_c L_{ac}\Big),\qquad w_c = \frac{\sum_b (P_{bc}+N_{bc})}{\sum_{c'}\sum_b (P_{bc'}+N_{bc'})}.
\end{equation}
This is direct standardisation \citep{fleiss2003rates}: the weights are the same for every product, so no product gains because its own users happen to discuss its strengths. The weights follow how often users of the category rate each area; they are our choice, and equal area weights change the first-ranked personal agent (Section~\ref{sec:sensitivity}). Individual criteria carry no separate weight in the score.

\subsection{The Feedback Score}

Let $z(\cdot)$ standardise a quantity across the products of a category, using the population standard deviation. Then
\begin{equation}
F_a = 50 + 10\, z\Big(\tfrac12\, z(\log S)_a + \tfrac12\, z(\logit G)_a\Big).
\end{equation}
A score of 50 is the category average of the combined measure: a product can reach it by being average on both measures, or well above average on one and well below on the other. Standardising first matters: a component with a wider spread has more influence than its nominal weight suggests \citep{paruolo2013ratings}. A geometric mean of a log-scaled popularity in $[0,1]$ and customer love looks like equal weighting, but popularity spans that whole range and customer love a narrow band around 0.5, so love could move such a score very little. Equal weights are the most common choice when no basis for other weights exists \citep{oecd2008handbook}, though they remain a value judgement; in prediction, equal weights on standardised predictors do almost as well as fitted ones \citep{dawes1979robust}. By construction each component has the same Pearson correlation with the score; their influence on the ranks need not be equal. Table~\ref{tab:standings} reports both components beside the score, so a reader who prefers other weights can apply them. We do not tune the weights and do not calibrate the score to any external survey; we did change how the two measures are combined after seeing the first version's ranking (Section~\ref{sec:limits}). Scores are relative to the category and are re-standardised at each build, so a score is comparable only within a build and a category.

A product with very few users is held back: log popularity keeps it low, and shrinkage holds its customer love near the norm until it has many ratings.

\subsection{Uncertainty}\label{sec:uncertainty}

We resample each product's users with replacement \citep{efron1993bootstrap}, moving all of a user's weeks together, as in a cluster bootstrap \citep{field2007bootstrapping}; we use 1,000 resamples with a fixed seed, and each recomputes the peer norms, the area weights, customer love, the standardisation and the score. Popularity is a count of accounts and is held fixed in the published intervals; two variants that also resample it change no product's rank; we do not report what they do to the intervals. We report 95\% percentile intervals, and for each product a \emph{rank range} from the 2.5th to the 97.5th percentile of its rank across resamples \citep{goldstein1996league}. The intervals express sampling variability among the accounts that posted, conditional on the counted sample, and do not cover labelling error, collection gaps or self-selection. Because popularity is held fixed and shrinkage pulls small products toward the norm, a product with very few users can have a narrow interval (Table~\ref{tab:standings}); it should not be read as precision.

The rank range describes how far a product's rank moves when the posting accounts are resampled. Percentile intervals of bootstrap ranks can cover the true rank less often than their nominal level when several products are nearly tied \citep{hall2009bootstrap,mogstad2024ranks}, so it is not a confidence set for the true rank. We read a wide rank range as ``not distinguishable'' and make no claim of 95\% coverage.

\subsection{Applying the method to another category}\label{sec:newcategory}

Two things are specific to a category: its sources and its codebook (the labelling instruction also names the category and, for personal agents, says what each product's name does and does not refer to). To add a category we (1) define it by the job its products are hired for, and write down how a product is admitted; (2) list the channels where its users post, and choose one set of kinds of route for the category; (3) induce the codebook from a sample of the category's own posts, stratified by product. Labelling, the first-hand filter, account review, the user-week, both components, the composite, the bootstrap and every parameter in Appendix~\ref{app:params} are shared, except that the entry bar was set after the coding roster was formed. The personal-agent category was built this way after the coding-agent category, with the same scoring code and the same parameters.

The method has three preconditions. The users of the products must write in public in volume: the entry bar for a new personal agent is 100 counted first-hand judging posts (Section~\ref{sec:data}), and shrinkage holds the customer love of the one coding agent below it at the norm. Posts must be attributable, through a venue the product owns or a name the labeller can resolve. And the category needs several products for a peer norm and a standardisation: this paper uses \CodingAgents{} and \PersonalAgents{}. Products whose users rarely post in public, such as much enterprise software, fall outside the method.

\section{Results}\label{sec:results}

\begin{table}[t]
\centering\footnotesize
\setlength{\tabcolsep}{4pt}
\begin{tabular}{rlrcccrccrr}
\toprule
 & Product & Score & 95\% int. & Rank range & Pop. & SoV \% & Love & 95\% int. & Users & Rated UW\\
\midrule
\multicolumn{11}{l}{\emph{Coding agents}}\\
1 & OpenCode & 70.8 & 69.5--72.0 & 1 & 0.880 & 11.94 & 0.611 & 0.601--0.619 & 32{,}588 & 16{,}069 \\
2 & Devin & 64.1 & 62.2--65.8 & 2 & 0.710 & 3.39 & 0.599 & 0.584--0.614 & 9{,}310 & 3{,}310 \\
3 & Pi & 59.3 & 57.6--60.7 & 3--4 & 0.661 & 2.34 & 0.576 & 0.563--0.587 & 7{,}162 & 2{,}780 \\
4 & Amp & 56.8 & 54.9--58.7 & 3--5 & 0.604 & 1.54 & 0.570 & 0.556--0.585 & 3{,}406 & 2{,}585 \\
5 & Claude Code & 55.6 & 54.5--56.9 & 4--5 & 1.000 & 28.96 & 0.480 & 0.472--0.488 & 82{,}892 & 44{,}481 \\
6 & OpenAI Codex & 52.0 & 50.8--53.2 & 6--7 & 0.952 & 20.33 & 0.465 & 0.457--0.473 & 65{,}012 & 46{,}903 \\
7 & Google Antigravity & 50.3 & 48.9--51.7 & 6--8 & 0.928 & 17.04 & 0.457 & 0.447--0.467 & 36{,}593 & 20{,}799 \\
8 & Zed & 48.2 & 47.0--49.5 & 8--10 & 0.607 & 1.58 & 0.509 & 0.500--0.518 & 4{,}581 & 1{,}616 \\
9 & Factory & 47.8 & 46.4--49.2 & 8--10 & 0.440 & 0.46 & 0.540 & 0.530--0.551 & 1{,}976 & 746 \\
10 & GitHub Copilot & 46.7 & 44.9--48.5 & 8--10 & 0.581 & 1.30 & 0.503 & 0.489--0.517 & 4{,}407 & 2{,}318 \\
11 & Cline & 44.1 & 43.1--45.2 & 11--12 & 0.491 & 0.66 & 0.504 & 0.496--0.512 & 2{,}629 & 818 \\
12 & Kiro & 42.9 & 41.6--44.2 & 11--13 & 0.493 & 0.68 & 0.494 & 0.484--0.504 & 1{,}870 & 886 \\
13 & Grok Build & 42.0 & 40.6--43.5 & 12--13 & 0.850 & 9.50 & 0.415 & 0.403--0.427 & 25{,}544 & 12{,}920 \\
14 & Warp & 40.1 & 39.6--40.7 & 14 & 0.361 & 0.25 & 0.502 & 0.498--0.506 & 785 & 219 \\
15 & Augment Code & 29.2 & 28.7--29.7 & 15 & 0.000 & 0.02 & 0.499 & 0.497--0.500 & 88 & 27 \\
\midrule
\multicolumn{11}{l}{\emph{Personal agents}}\\
1 & Muse & 76.3 & 75.2--77.1 & 1 & 1.000 & 30.29 & 0.612 & 0.603--0.621 & 91{,}997 & 41{,}257 \\
2 & Hermes Agent & 64.7 & 63.1--66.1 & 2 & 0.852 & 13.71 & 0.553 & 0.541--0.565 & 36{,}838 & 19{,}466 \\
3 & Hark & 53.8 & 52.0--55.4 & 3--4 & 0.520 & 2.33 & 0.525 & 0.511--0.537 & 7{,}125 & 4{,}443 \\
4 & Grok Bot & 51.7 & 50.3--53.1 & 3--5 & 0.929 & 20.73 & 0.449 & 0.440--0.458 & 61{,}248 & 30{,}593 \\
5 & OpenClaw & 51.1 & 49.5--52.8 & 4--6 & 0.800 & 10.38 & 0.464 & 0.452--0.477 & 34{,}242 & 11{,}566 \\
6 & Instinct & 49.2 & 48.0--50.3 & 5--6 & 0.308 & 0.75 & 0.524 & 0.515--0.532 & 2{,}552 & 638 \\
7 & Claude Duet & 46.4 & 44.9--48.1 & 7--9 & 0.814 & 11.21 & 0.429 & 0.416--0.441 & 21{,}747 & 6{,}783 \\
8 & ChatGPT Dots & 45.5 & 44.0--47.0 & 7--10 & 0.763 & 8.53 & 0.429 & 0.418--0.441 & 22{,}871 & 7{,}790 \\
9 & Wabi & 45.0 & 43.9--46.2 & 7--10 & 0.206 & 0.44 & 0.509 & 0.500--0.518 & 1{,}289 & 320 \\
10 & Gemini Spark & 43.6 & 42.5--44.6 & 9--12 & 0.299 & 0.71 & 0.484 & 0.476--0.492 & 3{,}614 & 1{,}086 \\
11 & Fo & 43.4 & 42.2--44.6 & 9--12 & 0.088 & 0.23 & 0.514 & 0.505--0.523 & 676 & 351 \\
12 & Cue & 42.1 & 40.7--43.5 & 10--12 & 0.248 & 0.54 & 0.482 & 0.470--0.493 & 1{,}580 & 613 \\
13 & Poke & 37.1 & 36.2--37.9 & 13 & 0.000 & 0.14 & 0.483 & 0.476--0.489 & 592 & 279 \\
\bottomrule
\end{tabular}
\caption{Feedback Bench 1.1, build of \BuiltOn{}, window \WindowStart{} to \WindowEnd{}. Pop.: popularity on the display scale. SoV: share of voice. Love: customer love, with 0.5 the peer norm. Users and rated user-weeks (overall stance) are unweighted counts. Scores are shown to one decimal; read them with the intervals and rank ranges. Grok Build includes Cursor, which was renamed to it on 30 November 2026 (Appendix~\ref{app:params}).}\label{tab:standings}
\end{table}

\begin{figure}[t]
\centering
\includegraphics[width=\linewidth]{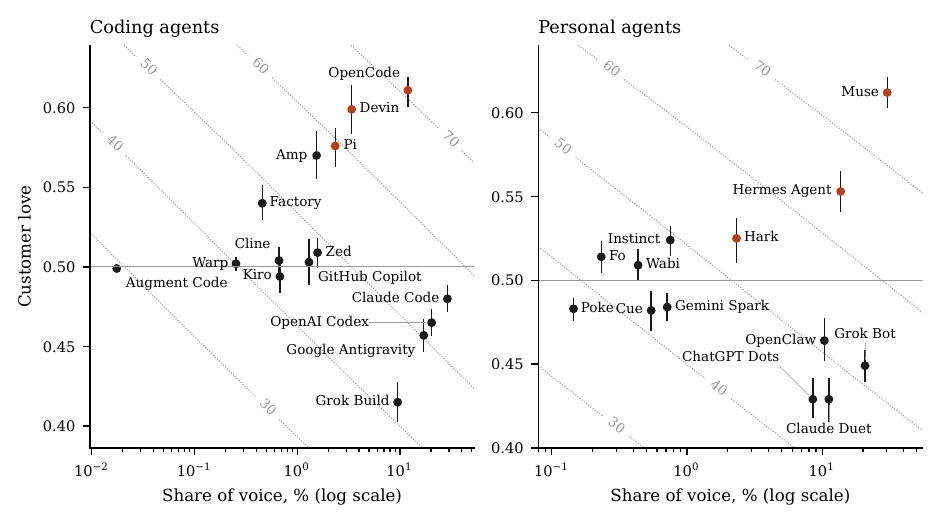}
\caption{Share of voice against customer love, with 95\% bootstrap intervals for customer love. Dotted lines are contours of equal Feedback Score, labelled with its value. The three highest-ranked products are in colour.}\label{fig:map}
\end{figure}

Table~\ref{tab:standings} and Figure~\ref{fig:map} give the standings.

The correlation between standardised log share of voice and standardised logit customer love is \CodingComponentCorr{} for coding agents and \PersonalComponentCorr{} for personal agents. With \CodingAgents{} and \PersonalAgents{} products these correlations are uncertain; they give no sign that either measure predicts the other. Shrinkage places products with few ratings near 0.5, which gives the plot of customer love against share of voice a funnel shape (Figure~\ref{fig:map}).

\CodingLeader{} leads the coding ranking at \CodingLeaderScore{} and \PersonalLeader{} the personal ranking at \PersonalLeaderScore{}, each with the rank range 1--1. Further down, rank ranges overlap, and most ranks in the middle of both tables are not separated from their neighbours. The two measures order products differently: the most-discussed coding agent has customer love below the peer norm and ranks fifth.

Customer love runs from \CodingLoveMin{} to \CodingLoveMax{} for coding agents and \PersonalLoveMin{} to \PersonalLoveMax{} for personal agents, while share of voice spans three orders of magnitude for coding agents (\CodingShareMin\% to \CodingShareMax\%) and two for personal agents (\PersonalShareMin\% to \PersonalShareMax\%). This asymmetry is why each measure is standardised before the two are combined (Section~\ref{sec:score}).

Coding-agent users complain more than they praise in eight of nine areas; the norm for account and support is \CodingAccountNorm\% positive. Personal-agent users are positive about task execution (\PersonalActNorm\%) and negative about the vendor (\PersonalVendorNorm\%) (Table~\ref{tab:areas}). Raw positive shares differ by area and by category, so the method compares a product with a peer norm, which puts the areas of one category on a common scale.

\begin{figure}[t]
\centering
\includegraphics[width=\linewidth]{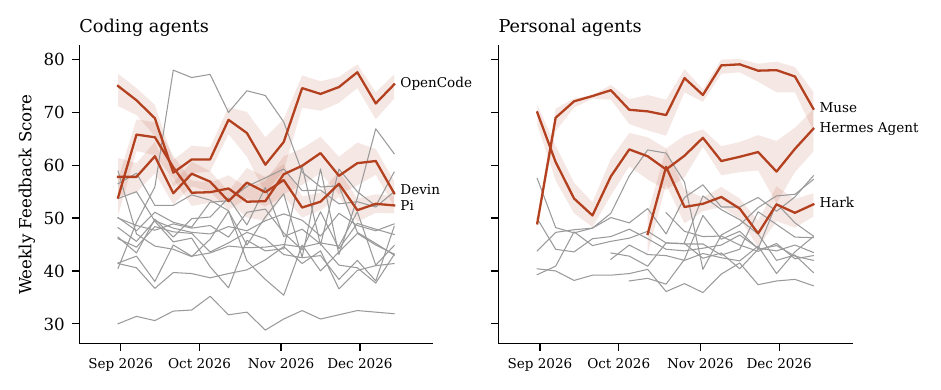}
\caption{Each week scored alone with the same method and no recency weight. The three products that lead the full-window ranking are in colour, with 95\% intervals. A product appears from the week it is first ranked.}\label{fig:weekly}
\end{figure}

Each week is also scored alone (Figure~\ref{fig:weekly}). Weekly scores move with real events, and also with changes in how posts are collected and labelled, and we have not separated these.

\section{Validity and robustness}\label{sec:validity}

\subsection{Agreement between labellers}

Two models from the same vendor agree on whether a post judges a product at $\kappa=0.75$ (coding) and $0.83$ (personal) \citep{cohen1960kappa}, and on polarity for 98\% of shared criteria. A model from a second vendor, given the same prompt, codebook and schema, agrees at $\kappa=0.69$ on \emph{judges} and 93.7\% on polarity. Agreement on \emph{about} is weaker: $\kappa=0.60$ across vendors and $0.55$ outside own venues, and $0.38$ and $0.76$ in the two pilots. The largest differences in the \emph{about} rate are for products whose names are also ordinary words, and we read this as disagreement about the sense of the name, which we have not tested. \emph{About} decides attribution outside own venues and so affects popularity; a variant that counts popularity from posts the labeller marks as about the product only, own-venue posts included, changes no rank, but it tests the inclusion rule, not the disagreement itself. Polarity agreement is a raw percentage over the criteria that both labellers assigned and is not chance-corrected. Cohen's $\kappa$ depends on how skewed the categories are \citep{artstein2008}; Table~\ref{tab:agreement} gives no intervals.

\begin{table}[t]
\centering\small
\begin{tabular}{lrrr}
\toprule
 & Coding pilot & Personal pilot & Cross-vendor\\
 & (same vendor) & (same vendor) & (coding)\\
\midrule
Post--product pairs & 308 & 1,080 & 3,110\\
\emph{About}, Cohen's $\kappa$ & 0.38 & 0.76 & 0.60\\
\emph{Judges}, Cohen's $\kappa$ & 0.75 & 0.83 & 0.69\\
Criteria overlap (Jaccard), both judge & 0.73 & 0.73 & 0.67\\
Area overlap (Jaccard) & 0.78 & 0.80 & 0.75\\
Polarity agreement on shared criteria & 98\% & 98\% & 93.7\%\\
\bottomrule
\end{tabular}
\caption{Agreement between two language-model labellers using the codebook (and, for the personal pilot and the cross-vendor sample, the production prompt). The cross-vendor sample is stratified by product with quotas proportional to the square root of post count and a floor of 60. Outside own venues, the cross-vendor $\kappa$ on \emph{about} is 0.55.}\label{tab:agreement}
\end{table}

\subsection{Does the labeller favour its vendor's product?}\label{sec:crossvendor}

The vendor of the production labeller makes one of the ranked coding agents (\OwnAgent). If the labeller favoured it, a labeller from another vendor would rate \OwnAgent{} less positively, by more than it shifts other products. We relabelled 3,110 post--product pairs from the first four weeks, covering the 17 coding agents on the roster at the time of the test (one has since left, and two are now ranked as one), with \XLab{}, using the same system prompt, codebook and schema and the same number of pairs per request (the output limit and the grouping of pairs into requests differed slightly). For each product we computed the positive share of criterion-level ratings under each labeller, the difference, and how far that difference stands out from the median difference of the other 16 products, with intervals from 2,000 bootstrap draws over pairs.

\begin{table}[t]
\centering\small
\begin{tabular}{lrrrl}
\toprule
Product & Pairs & \LabOne{} & \XLab{} & Difference (95\% int.)\\
\midrule
\OwnAgent{} & 514 & 38.6\% & 40.4\% & $+1.9$ ($-3.9$ to $+7.7$)\\
\OtherAgent{} & 609 & 23.4\% & 31.2\% & $+7.9$ ($+2.1$ to $+13.9$)\\
Median of the other products & & & & $-0.5$\\
\bottomrule
\end{tabular}
\caption{Positive share of criterion-level ratings on the same pairs under two labellers. \OwnAgent{} is made by the vendor of \LabOne{}; \OtherAgent{} by the vendor of \XLab{}. Fifteen further products have intervals that include zero.}\label{tab:crossvendor}
\end{table}

Table~\ref{tab:crossvendor} gives the comparison. The second labeller rates \OwnAgent{} 1.9 points \emph{more} positively, in line with other products ($+2.4$ relative to the median, interval $-4.9$ to $+9.0$). The one product that stands out is \OtherAgent{}, made by the second labeller's vendor: \XLab{} rates it 7.9 points more positively than \LabOne{} does, 8.4 points above the median shift (interval $+1.0$ to $+15.1$). The comparison for \OtherAgent{} mirrors the one for \OwnAgent{} and was added after it; neither is corrected for multiplicity. Two labellers cannot say which is right: either \XLab{} favours its vendor's product or \LabOne{} is harsher on it, which would itself be a bias of the production labeller. The product order by positive share is stable across labellers (Spearman 0.93 between the two sets of shares across the 17 products). The interval for \OwnAgent{} excludes a favour of more than about four points (five relative to the median) but not a smaller one, so the result is that no favour is detectable and a smaller one cannot be ruled out. This test compares raw rating shares of a sample stratified by product, with intervals over pairs and not users; it covers the first four weeks, coding agents and \LabOne{} only, and not \LabTwo{} or the personal category, where each of the two vendors also has a ranked product.

\subsection{Sensitivity}\label{sec:sensitivity}

\begin{table}[t]
\centering\footnotesize
\begin{tabular}{lrlrrlr}
\toprule
 & \multicolumn{3}{c}{Coding agents} & \multicolumn{3}{c}{Personal agents}\\
Variant & $\tau$ & First & Max move & $\tau$ & First & Max move\\
\midrule
\multicolumn{7}{l}{\emph{Combination}} \\
Min-max mean & 1.000 & OpenCode & 0 & 0.974 & Muse & 1 \\
Mean rank & 0.943 & OpenCode & 2 & 0.821 & Muse & 3 \\
Geometric mean & 1.000 & OpenCode & 0 & 0.974 & Muse & 1 \\
1.0 formula & 0.619 & OpenCode & 8 & 0.769 & Muse & 4 \\
\multicolumn{7}{l}{\emph{Parameters}} \\
m 50 & 0.943 & OpenCode & 2 & 0.897 & Muse & 2 \\
m 100 & 0.962 & OpenCode & 1 & 0.949 & Muse & 1 \\
m 400 & 0.981 & OpenCode & 1 & 0.974 & Muse & 1 \\
Equal weights & 0.924 & OpenCode & 3 & 0.923 & Hermes Agent & 2 \\
No paying & 0.905 & Devin & 2 & 0.846 & Muse & 4 \\
\multicolumn{7}{l}{\emph{Rules}} \\
About-only popularity & 1.000 & OpenCode & 0 & 1.000 & Muse & 0 \\
Norm includes own users & 1.000 & OpenCode & 0 & 0.949 & Muse & 1 \\
Devin, no Windsurf & 1.000 & OpenCode & 0 & -- & -- & -- \\
Devin, no Windsurf names & 1.000 & OpenCode & 0 & -- & -- & -- \\
Antigravity, no Gemini CLI & 1.000 & OpenCode & 0 & -- & -- & -- \\
Antigravity, no Gemini CLI names & 1.000 & OpenCode & 0 & -- & -- & -- \\
\multicolumn{7}{l}{\emph{Bootstraps}} \\
Popularity resampled, all users & 1.000 & OpenCode & 0 & 1.000 & Muse & 0 \\
Popularity resampled, per agent & 1.000 & OpenCode & 0 & 1.000 & Muse & 0 \\
\multicolumn{7}{l}{\emph{One component}} \\
Popularity alone & 0.524 & Claude Code & 8 & 0.718 & Muse & 4 \\
Customer love alone & 0.486 & OpenCode & 7 & 0.308 & Muse & 7 \\
\multicolumn{7}{l}{\emph{Recency}} \\
Half-life 2 weeks & 0.848 & OpenCode & 3 & 0.846 & Muse & 3 \\
Half-life 8 weeks & 0.886 & OpenCode & 3 & 0.949 & Muse & 1 \\
No recency weighting & 0.829 & Devin & 4 & 0.897 & Muse & 2 \\
\bottomrule
\end{tabular}
\caption{One-at-a-time sensitivity. $\tau$: Kendall's $\tau_b$ against the published order. First: the product ranked first under the variant. Max move: the largest change in any product's rank. Source variants exist only for coding agents.}\label{tab:sensitivity}
\end{table}

We rerun the full ranking under 22 variants (18 for personal agents) that each change one choice, a one-at-a-time form of the uncertainty and sensitivity analysis of composite indicators \citep{saisana2005uncertainty,oecd2008handbook} (Table~\ref{tab:sensitivity}; Figure~\ref{fig:grid} in the appendix). The combination variants are the min-max mean (log share of voice and logit customer love, each rescaled to $[0,1]$ across products and then averaged), the mean rank (the sum of a product's ranks on the two components, ties broken by the published score), the standardised geometric mean (the geometric mean of $100+10\,z(\log S)$ and $100+10\,z(\logit G)$) and the 1.0 formula, which version 1.0 used (Section~\ref{sec:score}), $100\sqrt{R\,G}$ with $R=\log(1+S/0.5\%)/\log(1+S_{\max}/0.5\%)$, where $S_{\max}$ is the leader's share. The parameter variants set $m$ to 50, 100 or 400, weight the nine areas equally ($1/9$ each), or drop the paying area and renormalise the other weights. The rule variants count popularity only from posts the labeller marks as about the product (this drops own-venue posts marked as not about), use a norm that includes the scored product's own users, and, for coding agents, remove from Devin the posts of the Windsurf subreddit and handle (and the reviews that are about Windsurf), or from Google Antigravity those of the Gemini CLI subreddit and handle, alone or together with posts elsewhere that name only the predecessor. The two bootstrap variants resample users for popularity as well, across the whole category or per product with Poisson weights. The remaining variants score by one component alone, set the half-life to 2 or 8 weeks, or remove the recency weight. We compare each with the published order by Kendall's rank correlation $\tau$ in its tie-corrected form $\tau_b$ \citep{kendall1938tau,kendall1945ties}. A high rank correlation can hide re-rankings of individual products \citep{ravallion2012mashup}, so Table~\ref{tab:sensitivity} also gives the largest change in any product's rank.

For personal agents, the leader is first under every variant but equal area weights, which put the second product first, and $\tau_b\geq0.82$ for every variant except the 1.0 formula and the single components. For coding agents, $\tau_b\geq0.82$ for the same variants, and the leader is first under all but three: dropping the largest area and removing the recency weight put the second product first, and popularity alone puts the most-discussed product first.

The single-component variants and the 1.0 formula change the ranking most (Table~\ref{tab:sensitivity}). Among the other variants, the largest effects for coding agents come from the recency weighting and the area weights: removing the recency weight gives $\tau=0.829$, a half-life of two weeks 0.848, and dropping the largest area (paying and limits, weight 0.304) 0.905. For personal agents they come from the mean-rank combination ($\tau=0.821$), dropping the largest area and a half-life of two weeks (0.846 each). Ten of the 22 variants for coding agents move no product's rank: the min-max mean, the standardised geometric mean, the about-only count, the norm that includes a product's own users, the four variants that remove predecessor sources, and the two bootstraps that also resample popularity. Three of the 18 variants for personal agents move none: the about-only count and the two bootstraps.

\section{Limitations}\label{sec:limits}

\paragraph{Labels.} Every label comes from a language model, and all agreement figures are between models, which is not accuracy: two models can make the same error. The codebooks were written and tuned with one vendor's models. The first-hand pass and the account review have no agreement study, the ranking has not been recomputed under a second labeller or with either filter switched off, and choices in setting up a model can change conclusions \citep{baumann2025hacking}. The labellers differ most on whether a post is about a product whose name is an ordinary word, and we have not audited attribution product by product.

\paragraph{Who posts and what is collected.} People who post are a self-selected part of the users \citep{olteanu2019social,hu2017selfselection,li2008selfselection}: reviewers over-represent extreme opinions and buyers predisposed to like the product, and the benchmark claims nothing about silent users. Comparing products cancels biases that shift every product alike, not those that differ by product. Popularity is a count of accounts, so it inherits gaps in collection.

\paragraph{Gaming.} The ranking can be gamed: businesses buy reviews from many hired accounts \citep{luca2016fake}, and each would count. Counting each account once a week, the first-hand filter, the dropping of referral codes and the account review catch applause and heavy, repetitive or vendor-voiced accounts; a distributed campaign of plausible first-hand posts would pass. Reviews that a platform marks as incentivised are counted. Shrinkage limits how far a few accounts can move customer love, not popularity.

\paragraph{Relative scores and choices.} Scores are relative to the products ranked: removing one moves other scores in this build by up to 5.1 points among coding agents and, if the leader is removed, 11.7 among personal agents. The weights, the shrinkage strength, the half-life and the embargo are judgment calls, and first place can depend on the area weights and the recency weighting (Section~\ref{sec:sensitivity}). We changed the design after seeing the ranking of the first version, with no held-out check.

\paragraph{Scope.} The score is not calibrated to surveys or usage data, and we have not tested whether it agrees with them or predicts adoption. Posts reach us in English or in the collection platform's translation. Of the prompts, only the first-hand one is reproduced (Appendix~\ref{app:prompt}); the labelling and account-review prompts and the codebook text are not. Both categories here are AI agents; the site also ranks generative media products, which this paper does not cover.

\section{Ethics, conflict of interest and data}\label{sec:ethics}

Feedback Bench is built and maintained by Enterpret, which sells feedback analytics to software companies; companies whose products are ranked here can be, or become, its customers. No vendor pays to be listed, removed or re-scored; each build is published on the public site in one step, the site has no vendor-specific access or preview, and one method applies to every product. The production labeller's vendor makes a ranked product; Section~\ref{sec:crossvendor} tests for the resulting bias.

All inputs are public posts. We publish aggregates and short quotes of public posts with a link to the source. Quotes appear as our collection platform stores them: in lower case, with non-English posts in English translation. Links, phone numbers, email and postal addresses and similar identifiers that the platform recognises are replaced by marks such as [link]; account handles that appear in a post are not removed. Quotes containing slurs are excluded. We do not publish per-author data or the raw corpus. Each build is published at \url{https://feedbackbench.com} with its rankings, criteria and requests in machine-readable form (\texttt{llms.txt}, CSV and JSON), the method text, and a form to challenge the method or report a suspected campaign. Results should be cited with the version and build date.

\section{Conclusion}

We have described one measurement design for ranking products from public feedback, applied it to two categories of AI products, and reported the checks we ran on it. The next steps are a test of the ranking under a second labeller and a study of how the score relates to adoption.

\section*{Use of AI tools}

This paper was written in collaboration with Claude, an AI model made by Anthropic. Claude wrote the code that generates the tables and figures from the build data, and drafted and revised the text under the author's direction. The author designed the method, made every methodological decision recorded here, reviewed the text, and takes full responsibility for the content. Claude is not listed as an author, because an AI system cannot take responsibility for a paper; this follows the policy of arXiv and of publishers such as Wiley and Taylor \& Francis.

This statement concerns the writing of the paper; the language models that label the posts are described in Section~\ref{sec:measure} and are not named.

\renewcommand{\bibfont}{\footnotesize}\setlength{\bibsep}{-0.2pt plus 0.3pt}

\appendix

\section{Parameters and collection notes}\label{app:params}

Among coding agents, Amp has no subreddit, Pi and Zed have no review page, and OpenAI Codex has no product handle and uses an X search. Among personal agents, nine have no subreddit, seven no Reddit search, five no YouTube search and six no app-store page. Poke is collected from its maker's X handle alone, and Gemini Spark from X search and YouTube only, because its other channels belong to a parent app. A product keeps the sources of a predecessor or an earlier name: Devin includes those of Windsurf, which became Devin Desktop, Google Antigravity those of Gemini CLI, which it replaced, and Grok Build those of Cursor, which was renamed Grok Build on 30 November 2026. Removing the Windsurf or the Gemini CLI sources changes no rank (Table~\ref{tab:sensitivity}). Grok Build is mostly Cursor's feedback, counted over the whole window, so no variant removes it.

Posts dated before a product's launch date are not counted. Six personal agents launched inside the window, on the dates of our roster: ChatGPT Dots on 29 September 2026, Fo and Cue on 28 September, Hark on 6 October, Wabi on 19 October and Claude Duet on 21 October. A product's first full week starts on the first Monday on or after its launch date, and it is ranked once that week is in the window.

\begin{table}[ht]
\centering\small
\begin{tabular}{lp{0.62\linewidth}}
\toprule
Parameter & Value\\
\midrule
Window & From \WindowStart{} to the latest full Monday-to-Sunday week\\
Unit & User-week per platform\\
Recency half-life $h$ & 4 weeks\\
Shrinkage strength $m$ & 200 weighted user-weeks\\
Norm smoothing & One praise and one complaint added\\
Area weights & Each area's share of all weighted rated area user-weeks\\
Combination & Equal weights on $z(\log S)$ and $z(\logit G)$\\
Score scale & Mean 50, standard deviation 10 (population SD)\\
Bootstrap & 1,000 resamples of users, seed 20260927\\
New-product embargo & One full week after launch\\
Entry bar (personal agents) & 100 counted first-hand judging posts, applied when a product is proposed\\
Account review trigger & 40 first-hand ratings of one product, the same text 3 times, or 2 posts in a team's voice\\
Text read per post & First 3,000 characters\\
\bottomrule
\end{tabular}
\caption{Main parameters of Feedback Bench 1.1.}
\end{table}

\section{First-hand instruction}\label{app:prompt}

The system instruction of the first-hand pass, with the category word left as a placeholder:

\begin{quote}\small
You read user posts about \emph{[category]} for a benchmark. Each post already takes a stance on the agent named in \texttt{agent}. Decide whether that stance comes from the author's own use of that agent. Judge each post independently.

First-hand: the author uses or has used the agent and reports what happened, what it did for them, what it cost them, or how it works in their own work. Praise and complaints both count. A user's reaction to a change counts when the post shows they use the agent (``I hit the new limit twice today'', ``switched my team to it last month'').

Not first-hand: a reaction to an announcement, release, benchmark, demo or price change with no sign of own use (``exciting release!'', ``64\% cheaper, wow'', ``this is the memory I'd want''); hopes, plans or intentions to try it; relaying what others report or what the vendor claims; news and commentary; promotion, sponsorship, giveaways, waitlists and sales pitches; questions that report no own experience.

Return firsthand true or false for every post.
\end{quote}

\section{Rank under each variant}

\begin{figure}[ht]
\centering
\includegraphics[width=0.95\linewidth]{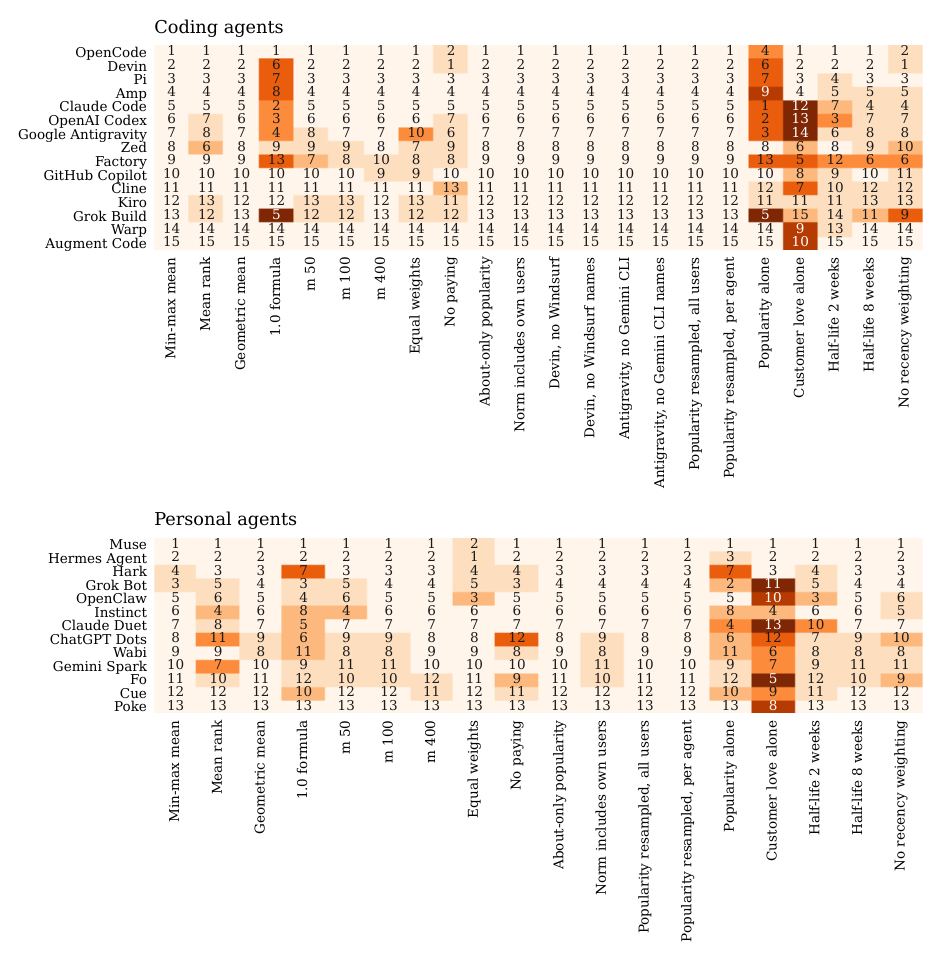}
\caption{Each product's rank under every sensitivity variant. Rows are in published order. Shading shows the distance from the published rank.}\label{fig:grid}
\end{figure}

Figure~\ref{fig:grid} gives each product's rank under every variant of Section~\ref{sec:sensitivity}.

\end{document}